\pdfoutput=1

\documentclass[10pt,twocolumn,letterpaper]{article}

\usepackage[pagenumbers]{wacv} %

\usepackage[accsupp]{axessibility}

\definecolor{wacvblue}{rgb}{0.21,0.49,0.74}
\usepackage[pagebackref,breaklinks,colorlinks,allcolors=wacvblue]{hyperref}
\usepackage{amsmath}
\usepackage{graphicx}   %
\usepackage{tikz}
\usetikzlibrary{arrows.meta, positioning, fit, backgrounds, calc}
\DeclareMathOperator*{\argmax}{arg\,max}
\usepackage{cuted}    %
\usepackage{caption}  %
\usepackage{booktabs,tabularx,array}

\def\wacvPaperID{1212} %
\def\confName{WACV}
\def\confYear{2027}

\title{CloudCLIP: Leveraging Point Clouds for Geolocalization of Images}

\author{Noah Oberweis\\
University of Luxembourg\\
{\tt\small noah.oberweis@uni.lu}
\and
Beltran Fiz\\
University of Luxembourg\\
{\tt\small beltran.fiz@uni.lu}
\and
Radu State\\
University of Luxembourg\\
{\tt\small radu.state@uni.lu}
}

\begin{document}

\maketitle

\begin{strip}
  \centering
  \includegraphics[width=\linewidth]{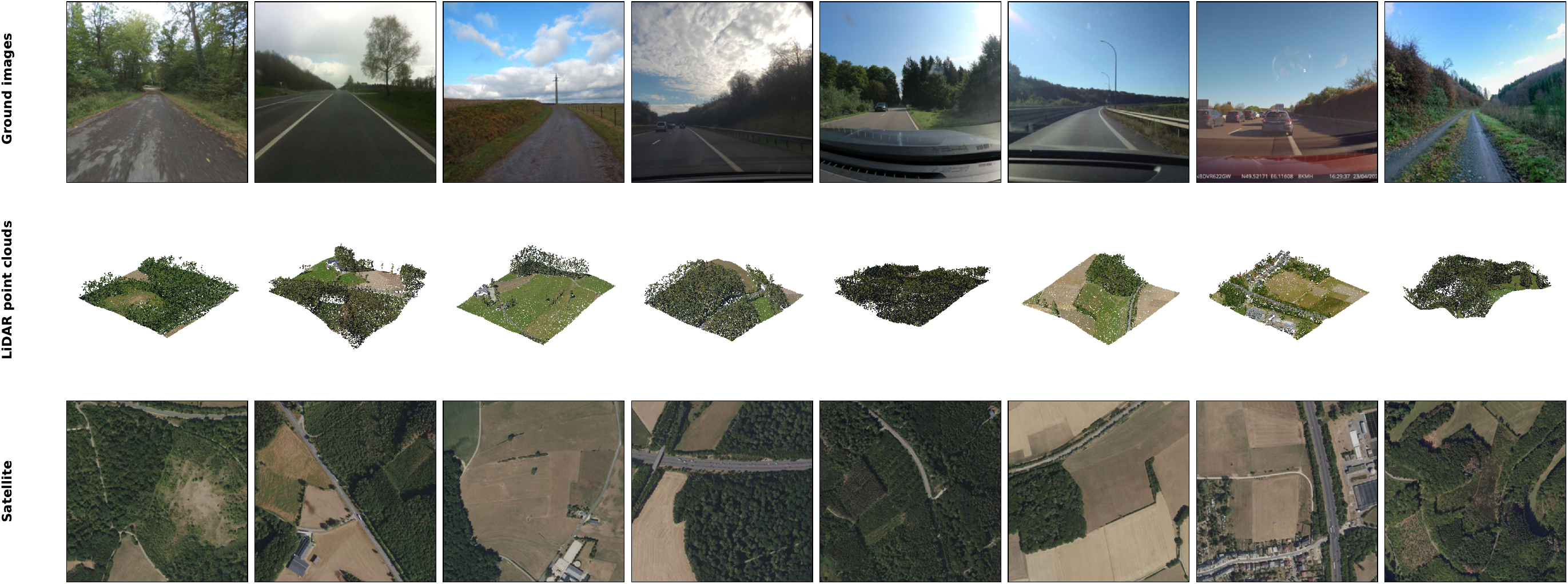}
  \captionof{figure}{Our CloudCLIP library: sampled ground images (top) with
  their corresponding LiDAR point clouds (middle) and satellite images (bottom), over Luxembourg.}
  \label{fig:teaser}
\end{strip}

\begin{abstract}
Image geo-localization has been studied extensively with deep learning. While recent methods nearly saturate retrieval benchmarks when the query is a panoramic image, performance on non-panoramic, ground-level queries still lags behind. We attribute this gap partly to appearance, lighting, and seasonal variations inherent to 2D imagery. We investigate whether 3D LiDAR point clouds, whose geometry is less sensitive to such nuisances, offer a more robust geo-localization target.

We introduce CloudCLIP, a contrastive image-to-point-cloud retrieval framework for ground-level geo-localization, and construct a country-wide multimodal benchmark over Luxembourg ($\approx 2,600 \text{km}^2$), with a city subset (Luxembourg City, $\approx 43\text{km}^2$), pairing ground images with airborne LiDAR scans and satellite imagery at city and country scales. We evaluate retrieval against LiDAR galleries of varying patch sizes and satellite-image baselines under held-out in-domain and cross-domain query sets. Building on this, we introduce TriCLIP, which uses point clouds as a shared geometric anchor between ground and satellite views, enabling auxiliary multimodal training. Across six patch configurations at two geographic scales, we find that point-cloud retrieval is strongest at fine granularity: at $50$ \,m patches it raises R@1 from $3.7\%$ to $5.5\%$ and cuts the median localization error from $1191$\,m to $420$\,m relative to a fine-tuned satellite baseline, whereas the satellite gallery retains an advantage at country scale. Increasing the point budget and batch size narrows that gap, and the tri-modal variant improves zero-shot cross-domain retrieval from $0.9\%$ to $6.9\%$ R@1 at $1000$ \,m patches, on par with a fine-tuned satellite baseline. Code, training scripts, and dataset construction tools are available at 
\url{https://gitlab.com/uniluxembourg/snt/sedan/papers/CloudCLIP}.
\end{abstract}

\section{Introduction}

Image geo-localization, predicting where a photograph was taken, is commonly cast as a cross-modal retrieval problem: a query image is embedded and matched against a gallery of references with known geo-location, most often satellite tiles. While recent methods have largely saturated retrieval benchmarks when the query is a panoramic street-view image, performance on ordinary non-panoramic ground-level queries still lags considerably behind. The current standard benchmark for non-panoramic ground-level image to satellite image retrieval is university-1652 \cite{zheng2020university1652multiviewmultisourcebenchmark}, a dataset consisting of satellite, ground-level and drone images from university buildings. The current highest score is achieved by \cite{zhang2025vicivlminstructedcrossviewimagelocalisation} with a R@1 ranking of 30.21\%. On the other hand, one of the standard benchmarks for panoramic image geolocalization is CVUSA \cite{workman2015localize}. This benchmark has been fully saturated with R@1 results of 98.71\%. This performance gap comes from multiple core differences between the problems. A key difficulty is that ground-level imagery is often less-standardized than panoramic images (often captured by Google Street-view cars) and only capture a limited field-of-view. 

We argue that this gap can be narrowed by changing the reference modality rather than the method. Airborne LiDAR point clouds encode the 3-D geometry of a location and are, by construction, less sensitive to lighting, season, and appearance. National mapping agencies now release dense LiDAR coverage of entire regions \cite{Lidar2024}, making point clouds a practical retrieval target, whose geometry is appearance-invariant. In this work we study whether replacing (or complementing) the satellite gallery with LiDAR point clouds improves ground-level image geo-localization, using only standard contrastive learning and no task-specific architectural changes.

Our approach builds on Transformers \cite{vaswani2023attentionneed}, which have been adapted to vision \cite{dosovitskiy2021imageworth16x16words} and enable joint training across modalities: CLIP \cite{radford2021learningtransferablevisualmodels} aligns image and text encoders in a shared space, and GeoCLIP \cite{cepeda2023geoclipclipinspiredalignmentlocations} adapts this recipe to geo-localization by aligning images with GPS coordinates encoded by random Fourier features.
Recent works have adapted Transformers architectures 3D point clouds. Point-cloud Transformers such as \citet{zhao2021pointtransformer} operate directly on the unordered point set, and the Point Transformer family has since been refined for efficiency and scale \citep{wu2022pointtransformerv2grouped, wu2024pointtransformerv3simpler}. The extra spatial dimension also admits alternative representations: multi-view projection to 2D, processed by standard image backbones \citep{chen2017multiview3dobjectdetection}, and voxelization onto a regular 3-D grid \citep{voxnet}. We adopt Point Transformer v3 \citep{wu2024pointtransformerv3simpler} as our point-cloud encoder for its scalability to the large, real-world scans in our dataset.

\begin{figure*}[!t]
\centering
\resizebox{0.8\textwidth}{!}{%
\begin{tikzpicture}[
  font=\normalsize,
  >={Latex[length=2.4mm]},
  node distance=8mm and 30mm,
  block/.style={rectangle, rounded corners=3pt, draw, thick,
                minimum width=38mm, minimum height=13mm, align=center},
  backbone/.style={block, fill=blue!8,  draw=blue!55},
  train/.style={block, fill=orange!16, draw=orange!85!black},
  io/.style={rectangle, rounded corners=2pt, draw=black!55, fill=black!3,
             minimum width=38mm, minimum height=15mm, align=center},
  loss/.style={circle, draw, very thick, fill=gray!12,
               minimum size=20mm, align=center},
  arr/.style={->, thick, draw=black!75},
]

\node[io]                        (gimg)  {Ground image $I$};
\node[backbone, below=of gimg]   (gdino) {DINOv3\\[-1pt]{\scriptsize shared, frozen/ft}};
\node[train,    below=of gdino]  (gtrunk){Ground trunk};
\node[below=12mm of gtrunk, minimum width=25mm, minimum height=5mm, inner sep=0pt] (gz) {};
\foreach \i in {0,...,4}
  \filldraw[draw=black!60, fill=green!12] ([xshift=\i*5mm]gz.south west) rectangle ++(5mm,5mm);
\node[below=1mm of gz] {$\hat{\phi}_{\mathrm{grd}}(I)$};

\node[io,       right=of gimg]   (pc)    {LiDAR $S_G$\\[-1pt]{\scriptsize subsample $N{=}8192$}};
\node[backbone, below=of pc]     (ptv3)  {PTv3 (Utonia)\\[-1pt]{\scriptsize frozen/ft}};
\node[train,    below=of ptv3]   (ptrunk){Point trunk};
\node[below=12mm of ptrunk, minimum width=25mm, minimum height=5mm, inner sep=0pt] (pz) {};
\foreach \i in {0,...,4}
  \filldraw[draw=black!60, fill=green!12] ([xshift=\i*5mm]pz.south west) rectangle ++(5mm,5mm);
\node[below=1mm of pz] {$\hat{\psi}(S_G)$};

\node[io,       right=of pc]     (sat)   {Satellite $A_G$};
\node[backbone, below=of sat]    (sdino) {DINOv3\\[-1pt]{\scriptsize shared, frozen/ft}};
\node[train,    below=of sdino]  (strunk){Satellite trunk};
\node[below=12mm of strunk, minimum width=25mm, minimum height=5mm, inner sep=0pt] (sz) {};
\foreach \i in {0,...,4}
  \filldraw[draw=black!60, fill=green!12] ([xshift=\i*5mm]sz.south west) rectangle ++(5mm,5mm);
\node[below=1mm of sz] {$\hat{\phi}_{\mathrm{sat}}(A_G)$};

\node[loss] (l1) at ($(gz)!0.5!(pz)+(0,-2.0)$) {InfoNCE\\[-1pt]\footnotesize$s_1(I,G)$};
\node[loss] (l2) at ($(pz)!0.5!(sz)+(0,-2.0)$) {InfoNCE\\[-1pt]\footnotesize$s_2(A_G,G)$};

\draw[arr] (gimg)  -- (gdino); \draw[arr] (gdino)  -- (gtrunk); \draw[arr] (gtrunk) -- (gz);
\draw[arr] (pc)    -- (ptv3);  \draw[arr] (ptv3)   -- (ptrunk); \draw[arr] (ptrunk) -- (pz);
\draw[arr] (sat)   -- (sdino); \draw[arr] (sdino)  -- (strunk); \draw[arr] (strunk) -- (sz);
\draw[arr] (gz) -- (l1);  \draw[arr] (pz) -- (l1);
\draw[arr] (pz) -- (l2);  \draw[arr] (sz) -- (l2);

\begin{scope}[on background layer]
  \node[fill=orange!7, rounded corners, inner sep=4mm,
        fit=(sat)(sz)(l2)] (satbg) {};
\end{scope}

\node[draw=blue!50, dashed, very thick, rounded corners, inner sep=4mm,
      fit=(gimg)(gz)(pc)(pz)(l1)] (ccbox) {};
\node[anchor=north west, font=\bfseries, text=blue!60] at (ccbox.south west)
  {CloudCLIP (image $\leftrightarrow$ point cloud)};
\node[anchor=north west, font=\bfseries, text=orange!80!black] at (satbg.south west)
  {TriCLIP: $+$ satellite branch};

\node[above=4mm of gimg, font=\bfseries] {Ground tower};
\node[above=4mm of pc,   font=\bfseries] {Point-cloud tower \normalfont(anchor)};
\node[above=4mm of sat,  font=\bfseries] {Satellite tower};

\node[below=7mm of ccbox.south, draw=black!40, rounded corners, inner sep=5pt, fill=white,
      align=left, font=\footnotesize]
  {\tikz\node[train,    minimum width=6mm, minimum height=4mm]{}; \ trained trunk\quad
   \tikz\node[backbone, minimum width=6mm, minimum height=4mm]{}; \ backbone (shared DINOv3; frozen \emph{or} fine-tuned)\quad
   \tikz\node[io,       minimum width=6mm, minimum height=4mm]{}; \ input};

\end{tikzpicture}}
\caption{ \textbf{CloudCLIP} aligns a ground
image with the reference LiDAR point cloud via the InfoNCE loss on $s_1$. \textbf{TriCLIP}
adds a satellite tower (shaded) that aligns satellite tiles to the \emph{same}
point-cloud anchor via a second InfoNCE loss on $s_2$; the image encoders share
the frozen DINOv3 backbone but keep separate trainable trunks. Each backbone is
frozen or fine-tuned depending on the experiment. Training minimizes
$\mathcal{L}_{\mathrm{Tri}}=\tfrac{1}{1+\lambda}(\mathcal{L}(s_1)+\lambda\mathcal{L}(s_2))$;
image geo-localization at inference uses the ground branch,
$G^\star=\argmax_{G\in\mathcal{C}} s_1(I,G)$.}
\label{fig:architecture}
\end{figure*}
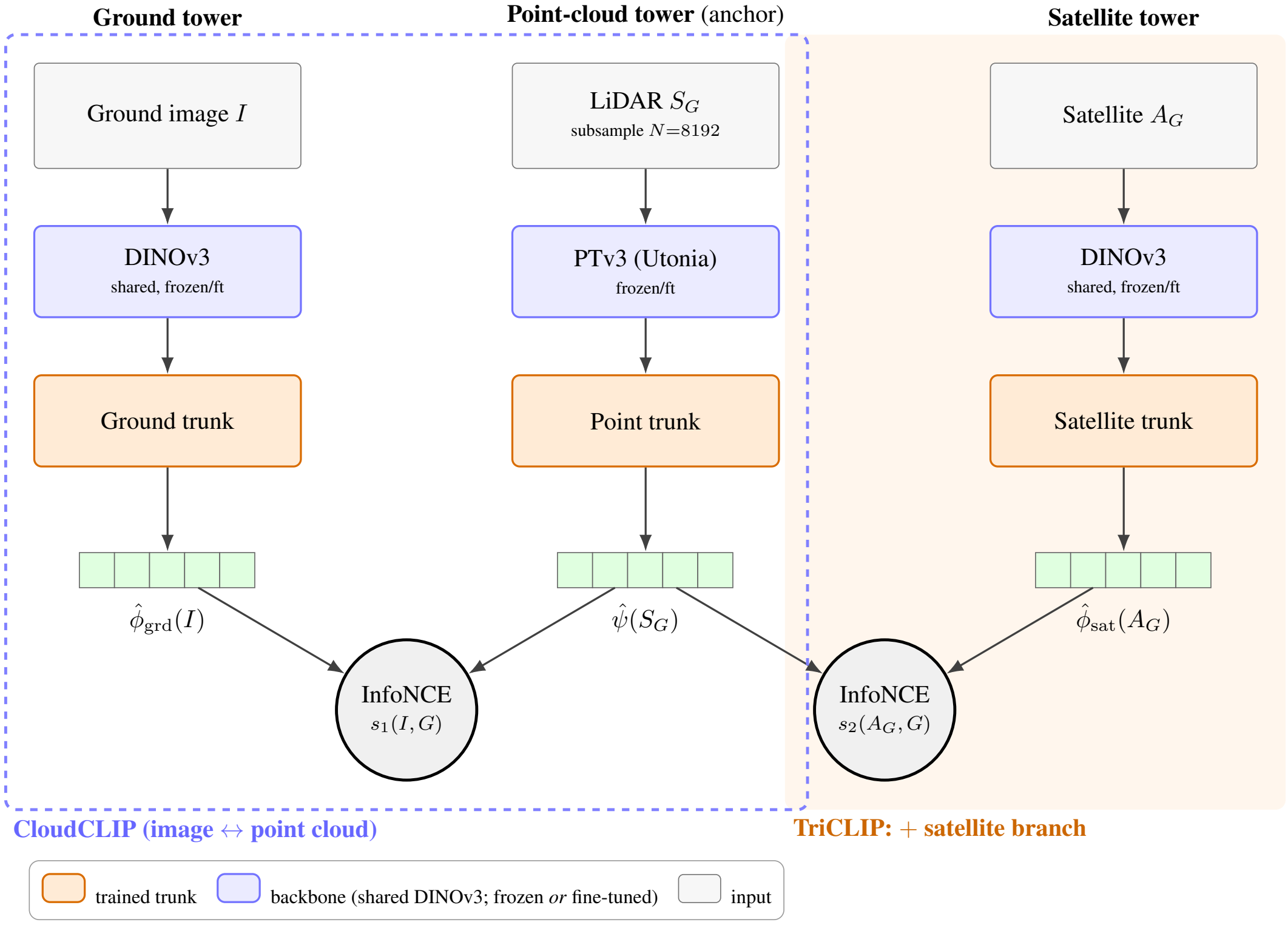

We connect image and point-cloud Transformers for geo-localization. Rather than encoding a location's raw GPS coordinates, as GeoCLIP does, we represent each location utilizing the surrounding LiDAR point cloud and encode that 3D structure with a Point Transformer, contrasting it against a pretrained image encoder in a shared embedding space. We call this base method \textbf{CloudCLIP}. We further introduce \textbf{TriCLIP}, a contrastive scheme that uses the point cloud as a shared anchor to jointly align ground-level images and satellite imagery. Figure \ref{fig:architecture} gives an overview of our approach.

Our main contributions are:
\begin{itemize}
    \item \textbf{A public multi-modal Luxembourg dataset.} We release a dataset
    pairing ground-level images \citep{Mapillary}, satellite imagery
    \citep{geoportail}, and LiDAR point clouds \citep{Lidar2024} over Luxembourg,
    in a \emph{national} split ($\approx 2,600\text{km}^2$) and a \emph{city} split ($\approx 43 \text{km}^2$). The gallery provides complete uniformly gridded coverage of an entire country rather than samples along road networks. Since the dataset consists of publicly available data, we publish the code that allows anyone to reconstruct it.
    
    \item \textbf{CloudCLIP.} To the best of our knowledge, this is the first work to use country-wide aerial LiDAR point clouds as the retrieval gallery for ground-level uncalibrated image geo-localization. Point clouds exceed the satellite-only baseline at finest patch size. In many cases, the geometric localization error is halved, while the satellite gallery remains stronger at country scale.

    \item \textbf{TriCLIP.} We extend contrastive training to three modalities, using point clouds as a shared anchor between ground and aerial views. The satellite branch acts as an auxiliary alignment signal, preserving in-distribution retrieval but improving zero-shot transfer to a different image source in most country-scale configurations.
\end{itemize}

\section{Related Work}

\textbf{Contrastive learning.}
Our training follows the contrastive paradigm popularized by SimCLR \citep{chen2020simpleframeworkcontrastivelearning} and CLIP \cite{radford2021learningtransferablevisualmodels} with the InfoNCE objective \cite{oord2019representationlearningcontrastivepredictive}. For the image backbone we use DINOv3 \cite{simeoni2025dinov3}, motivated by the strong cross-view localization results of its predecessor DINOv2 \cite{oquab2024dinov2learningrobustvisual} in \cite{zhang2025vicivlminstructedcrossviewimagelocalisation}.

\textbf{GeoCLIP.}
Our method is most directly inspired by GeoCLIP \citep{cepeda2023geoclipclipinspiredalignmentlocations}. Like GeoCLIP, we use a CLIP-style image encoder and align images against an encoded representation of location via a contrastive loss over the resulting similarity matrix. Our novelty lies in the location encoder. GeoCLIP encodes raw GPS coordinates: it applies an Equal Earth projection (EEP), computes random Fourier features (RFF) at several frequencies, passes each through a separate MLP, and aggregates them into a single location embedding. Instead of relying on the coordinates alone, we exploit the availability of LiDAR 3D point-cloud scans as a richer, geometric representation of each location, and encode this high-dimensional data into the shared feature space with a 3D point-cloud transformer.

\textbf{3D point-cloud encoders.} We embed the point clouds with Point Transformer V3 (PTv3) \cite{wu2024pointtransformerv3simpler}, which, unlike its predecessors \cite{wu2022pointtransformerv2grouped, zhao2021pointtransformer}, serializes points along space-filling curves instead of querying explicit neighborhoods and thus scales near-linearly in the number of points.

\textbf{Image-to-point-cloud localization.}
A related line of work localizes a camera image against 3D point-cloud maps by learning a shared image–LiDAR embedding \cite{feng20192d3dmatchnetlearningmatchkeypoints, puligilla2023liploclidarimagepretraining, xie2024modalinkunifyingmodalitiesefficient, li2024saliencyi2plocsaliencyguidedimagepointcloud, Zhao-2023-139768, liao2022kitti360noveldatasetbenchmarks}, but they typically operate at street or driving scale and assume co-located, panoramic, and/or calibrated camera--LiDAR captures. Some of these methods, e.g. LIP-Loc \cite{puligilla2023liploclidarimagepretraining} and SaliencyI2PLoc \cite{li2024saliencyi2plocsaliencyguidedimagepointcloud}, are contrastive, and we follow a similar approach. However, these methods are trained on driving data, where camera and LiDAR are mounted on the same car, whereas our images and airborne scans are linked only by location. Closest to our work is \cite{YANG202622}, which introduces a dataset of ground-level images, terrestrial LiDAR scans, and aerial LiDAR scans, although it covers only subregions of three cities. Our setting differs in three aspects: (i) our point clouds are exclusively from \emph{aerial} LiDAR rather than on-board scanners; (ii) we cast localization as retrieval over a large gallery at city-to-country scale; and (iii) our ground images are uncalibrated, in-the-wild photographs with no paired LiDAR capture, matched to the reference clouds only through their geographic location.
\section{Methodology}\label{sec:methodology}
\subsection{Problem Formulation}\label{sec:problem}
Let $\mathcal{I}$ be the space of images and $\mathcal{G}\subset\mathbb{R}^2$ the
space of GPS coordinates. Image geo-localization seeks a map
$f:\mathcal{I}\rightarrow\mathcal{G}$ from an image $I$ to the coordinates $G$ at
which it was captured. This map is inherently ill-posed: visually similar images
can originate from distinct locations, so no deterministic $f$ is well defined.
We therefore adopt a probabilistic view and estimate the conditional distribution
$\mathbb{P}(G\mid I)$.

The central idea of this work is how a location $G$ is represented. Rather
than encoding the raw coordinates as GeoCLIP
\citep{cepeda2023geoclipclipinspiredalignmentlocations} does with random Fourier
features we represent each location by the surrounding 3D LiDAR point cloud
$S_G = h(G)$, the scan within a square with width p centered at $G$. Because $h$ is
deterministic given complete LiDAR coverage, $S_G$ is an information-rich, encoding of the location. It combines appearance-invariant 3D geometry with satellite imagery derived colour channels. We learn $\mathbb{P}(G\mid I)$
through this representation via two encoders: an image encoder
$\phi:\mathcal{I}\rightarrow\mathbb{R}^d$ and a point-cloud (location) encoder
$\psi:\mathcal{S}\rightarrow\mathbb{R}^d$, mapping both modalities into a shared
$d$-dimensional embedding space.

We estimate the encoders from a dataset
$D_{\textit{train}}=\{(I_i,G_i,S_{G_i})\}_{i=1}^N$ and evaluate on a disjoint set
$D_{\textit{test}}=\{(\tilde{I}_i,\tilde{G}_i,\tilde{S}_{\tilde{G}_i})\}_{i=1}^K$,
where the query images and the query regions are unseen during
training.

A retrieval formulation makes localization tractable at scale. Since we target
country-scale localization and have complete LiDAR coverage of Luxembourg
\citep{Lidar2024,geoportail}, we build a catalogue
$\mathcal{C}=\{(G,S_G)\}$ by sampling a uniform grid of coordinates over the
search space and extracting a square point cloud with sidelength $p$ centered at every gridpoint.
This decouples retrieval from the availability of reference imagery: as in
GeoCLIP, the gallery is a dense coordinate grid rather than a set of photographs. This means that every query images has a point cloud counterpart. 
In Section~\ref{sec:TriCLIP} we extend the formulation to a third modality by
additionally associating each location with a satellite image $A_G$, and use the
point cloud as a shared anchor between ground-level and aerial views (TriCLIP).
\subsection{CloudCLIP}\label{sec:cloudclip}
\subsubsection{Model Architecture}
CloudCLIP instantiates the two encoders $\phi$ and $\psi$ described in
Section~\ref{sec:problem} and is trained contrastively to match a query image to
its corresponding LiDAR scan in the catalogue $\mathcal{C}$.

\textbf{Image encoder $\phi$.} We encode the query image with a DINOv3
vision transformer \citep{simeoni2025dinov3}, chosen for the strong cross-view
localization performance of the DINO family
\citep{oquab2024dinov2learningrobustvisual,
zhang2025vicivlminstructedcrossviewimagelocalisation}. The backbone is kept
frozen for some of our experiments. Therefore, we add a small, trainable 2-layer MLP on top of its cls token followed by a projection head that maps into the shared $d$-dimensional space.

\textbf{Location encoder $\psi$.} We embed the reference LiDAR scans with Point Transformer V3 (PTv3) \citep{wu2024pointtransformerv3simpler}. The third iteration of the Point Transformer excels at large point clouds: it serializes points along space-filling curves instead of relying on explicit neighborhood queries (e.g.\ $k$-nearest neighbors), so encoding scales near-linearly in the number of points. This efficiency is essential in our setting, where a tile with width of up to $p=1000m$ will lose too much structural information, with a small number of points. We use point clouds with up to $16\,384$ points, which makes the utilization of PTv3 necessary. Every point is represented as a 6-dimensional datapoint, where the first three coordinates represent its position and the the remaining three dimensions represent the color of the point in RGB. We will both initialize PTv3 from a publicly released, large-scale self-supervised pretrained checkpoint \cite{zhang2026utoniaencoderpointclouds}, and train a smaller from scratch PTv3 specifically for the purpose of geo-localization. Mirroring the image branch, we train a small head on top of its pooled output that projects into the shared $d$-dimensional embedding space in the experiments with a frozen backbone.

\subsubsection{Loss-Function}\label{sec:lossfunc}
We score a query image against every target point cloud entry with the cosine similarity of their embeddings. Using the same notation as in Section \ref{sec:problem} we get
\[
s(I,G)=\big\langle \hat{\phi}(I),\,\hat{\psi}(S_G)\big\rangle,
\qquad \hat{\phi}=\phi/\lVert\phi\rVert,\ \ \hat{\psi}=\psi/\lVert\psi\rVert,
\]
and model the posterior as a temperature-scaled softmax over the current batch $B$,
\[
\mathbb{P}(G\mid I)=
\frac{\exp\!\big(s(I,G)/\tau\big)}
     {\sum_{G'\in B}\exp\!\big(s(I,G')/\tau\big)},
\]
which corresponds to the InfoNCE objective
\citep{oord2019representationlearningcontrastivepredictive}. Localization is then
the maximum-a-posteriori grid point
\[
G^\star=\argmax_{G\in\mathcal{C}}\ \mathbb{P}(G\mid I)
       =\argmax_{G\in\mathcal{C}}\ s(I,G).
\]
\subsection{TriCLIP}\label{sec:TriCLIP}
CloudCLIP uses point clouds as the only retrieval target. TriCLIP additionally
exploits a satellite image $A_G$ available at each location $G$. The motivation is
that a complete point cloud $S_G$ contains the structural information visible both
in a ground-level image and in a top-down satellite image: it is a
viewpoint-agnostic 3D representation of the location. Direct
ground-to-satellite retrieval is hard because the two views are related by an
extreme viewpoint change; the point cloud, which can be matched from any viewing
direction, is therefore a natural anchor between them.

Formally, $S_G=h(G)$ and $A_G=a(G)$ are deterministic functions of the location:
the point cloud and the satellite tile are two alternative views of the same
place. Rather than modelling a probabilistic chain, we treat the three modalities
as views that should be mutually consistent in a shared embedding space, and align
both images to the point-cloud anchor. Training data thus takes the form
$D_{\textit{train}}=\{(I_i,G_i,S_{G_i},A_{G_i})\}_{i=1}^N$, evaluated on a disjoint
$D_{\textit{test}}=\{(\tilde I_i,\tilde G_i,\tilde S_{\tilde G_i},\tilde A_{\tilde G_i})\}_{i=1}^K$.

\subsubsection{Model Architecture}
TriCLIP reuses the CloudCLIP architecture and adds a satellite encoder. Ground and
satellite images are encoded by $\phi_{\mathrm{grd}}$ and $\phi_{\mathrm{sat}}$,
which share the frozen DINOv3 backbone but have separate trainable MLP trunks, since ground and aerial imagery differ strongly in appearance. The point-cloud encoder $\psi$ is unchanged from CloudCLIP.

\subsubsection{Loss Function}
Both image modalities are contrasted against the point-cloud gallery. With
$\hat{x}=x/\lVert x\rVert$, we define two similarities,
\begin{align*}
s_1(I,G)&=\big\langle \hat{\phi}_{\mathrm{grd}}(I),\,\hat{\psi}(S_G)\big\rangle,\\
s_2(A_G,G)&=\big\langle \hat{\phi}_{\mathrm{sat}}(A_G),\,\hat{\psi}(S_G)\big\rangle,
\end{align*}
and two softmax posteriors over the catalogue $\mathcal{C}$,
$\mathbb{P}_1(G\mid I)\propto\exp(s_1/\tau)$ and
$\mathbb{P}_2(G\mid A_G)\propto\exp(s_2/\tau)$. The TriCLIP objective is the weighted
sum of the two (symmetric) InfoNCE losses,
\[
\mathcal{L}_{\mathrm{Tri}}
= \frac{1}{1+\lambda}\Big(\mathcal{L}_{\mathrm{InfoNCE}}(s_1)
      + \lambda\,\mathcal{L}_{\mathrm{InfoNCE}}(s_2)\Big),
\]
where $\lambda$ balances the satellite term. In our experiments, we set $\lambda=1$. The satellite branch acts as an
auxiliary alignment signal: because both images are pulled toward the same
point-cloud anchor, it regularizes the shared space and empirically leaves in-distribution ranking largely unchanged while improving transfer to unseen image sources. At inference, image geo-localization uses the ground
branch alone,
\[
G^\star=\argmax_{G\in\mathcal{C}}\ \mathbb{P}_1(G\mid I)
       =\argmax_{G\in\mathcal{C}}\ s_1(I,G),
\]
since the query's satellite tile is not available.

\section{Experiments}\label{sec:experiments}
We evaluate the methodology of Section~\ref{sec:methodology} at two scales:
Luxembourg City ($\approx 43\text{km}^2$) and the full country of Luxembourg ($\approx 2,600 \text{km}^2$). The Luxembourgish government
provides two national LiDAR surveys, from 2019 and 2024~\citep{Lidar2024}, where we use the 2024 point clouds throughout. The code was written and annotated with LLM-assistance. All code and annotations were subsequently reviewed and verified by the authors. The model used during development is Claude Code (Opus 4.8).

\subsection{Data}\label{subsec:Data}

\textbf{Point clouds and satellite images.}
The 2024 survey partitions the area of Luxembourg ($\approx 2,600\text{km}^2$) into 1,293 cells. Each interior cell is
subdivided into 9 tiles of $500\,\text{m}\times500\,\text{m}$ (fewer for cells on the national border). The resulting tiles contain geometric data from 2024 LiDAR scans and are coloured using satellite imagery from the preceding year. We download all tiles and re-tile them into square reference patches on a regular grid. For a patch size $p$ and spacing $h$, we place grid centres over the bounding box of all points in the dataset $[x_{\min},x_{\max}]\times[y_{\min},y_{\max}]$ with centre $(i,j)$ at
$\big(x_{\min}+(i+\tfrac12)h,\ y_{\min}+(j+\tfrac12)h\big)$. Each reference patch is the square of side $p$ centered at the points $(i,j)$. For every patch size we use two grids: an aligned grid ($h=p$, patches tile without overlap) and an
overlapping grid ($h=p/2$). Table~\ref{tab:nationalpatches} and Table \ref{tab:Citypatches} list the national and city configurations alongside the corresponding number of reference patches. For TriCLIP we additionally download, from \citet{geoportail}, a satellite orthophoto covering the exact footprint of each patch.
For the city-scale experiments we apply the same procedure restricted to the
bounding box in Table~\ref{tab:samplingBox}.

\textbf{Mapillary images.}
As training and query inputs we use the Mapillary API~\citep{Mapillary} to
download 245{,}804 street-level images within the bounding box
$[49.438664, 50.190968]\times[5.724564, 6.540985]$ (latitude $\times$ longitude).
For each experiment we discard images not covered by the reference gallery, i.e
images whose nearest patch centre lies farther than $t$m away, as measured in haversine distance. We decided to fix $t=1000$ for national experiments and $t=250$ for city-wide experiments. It is important to keep $t$ constant over a test-scale, to ensure training data consistency. However, we decided to vary $t$ between the nation-wide and the city-wide tests and scale it with the maximum patchwidth per region.\\
Additionally, we also exclude all point clouds during training that do not contain any training images. Those target classes will however be included during testing.

\begin{table}[b]
  \centering
  \small
  \setlength{\tabcolsep}{3pt}
  \begin{tabular}{@{}lcc@{}}
    \toprule
    Patch size $p$ & Aligned ($h{=}p$) & Overlapping ($h{=}p/2$)\\
    \midrule
    $250\,$m  & $250\,$m (41,691 patches)  & $125\,$m (166,777 patches)\\
    $500\,$m  & $500\,$m (10,402 patches)  & $250\,$m (41,606 patches)\\
    $1000\,$m & $1000\,$m (2,583 patches)& $500\,$m (10,348 patches)\\
    \bottomrule
  \end{tabular}
  \caption{National-scale ($\approx 2,600 \text{km}^2$) patch configurations. For each patch size $p$ we build an
  aligned grid ($h=p$) and a $50\%$-overlapping grid ($h=p/2$).}
  \label{tab:nationalpatches}
\end{table}

\begin{table}[t]
  \centering
  \small
  \setlength{\tabcolsep}{3pt}
  \begin{tabular}{@{}lcc@{}}
    \toprule
    Patch size $p$ & Aligned ($h{=}p$) & Overlapping ($h{=}p/2$)\\
    \midrule
    $50\,$m  & $50\,$m (17,132 patches)  & $25\,$m (68,313 patches)\\
    $100\,$m  & $100\,$m (4,291 patches) & $50\,$m (17,046 patches)\\
    $250\,$m & $250\,$m (691 patches)& $125\,$m (2,715 patches)\\
    \bottomrule
  \end{tabular}
  \caption{City-scale patch configurations. For each patch size $p$ we build an
  aligned grid ($h=p$) and a $50\%$-overlapping grid ($h=p/2$).}
  \label{tab:Citypatches}
\end{table}

\begin{table}[t]
  \centering
  \begin{tabular}{@{}lcc@{}}
    \toprule
    Luxembourg City & Minimum & Maximum\\
    \midrule
    Latitude ($^\circ$)  & 49.564520 & 49.630812\\
    Longitude ($^\circ$) & 6.087231  & 6.167210\\
    \bottomrule
  \end{tabular}
  \caption{Bounding box of the Luxembourg City region used for the city-scale
  training data and reference gallery.}
  \label{tab:samplingBox}
\end{table}

\subsection{Evaluation}\label{subsec:eval}

\begin{table*}[!t]
\centering
\footnotesize
\setlength{\tabcolsep}{3pt}

\begin{tabular}{@{}llcccccccccccc@{}}
\toprule
 & Method
 & \multicolumn{2}{c}{p50/s50}
 & \multicolumn{2}{c}{p50/s25}
 & \multicolumn{2}{c}{p100/s100}
 & \multicolumn{2}{c}{p100/s50}
 & \multicolumn{2}{c}{p250/s250}
 & \multicolumn{2}{c}{p250/s125} \\
\cmidrule(lr){3-4}
\cmidrule(lr){5-6}
\cmidrule(lr){7-8}
\cmidrule(lr){9-10}
\cmidrule(lr){11-12}
\cmidrule(lr){13-14}

 & & R@1 & geo & R@1 & geo & R@1 & geo
   & R@1 & geo & R@1 & geo & R@1 & geo \\
   
\midrule %
pretrained & Baseline finetuned & 3.7 & 1191 & 2.2 & 894 & \textbf{7.8} & \textbf{530} & \textbf{5.6} & 880 & \textbf{49.9} & \textbf{142} & \textbf{17.8} & \textbf{181} \\
 & Baseline frozen & 2.3 & 1133 & 1.9 & 994 & 6.7 & 665 & 3.7 & 719 & 43.9 & 189 & 14.0 & 255 \\
 & CloudCLIP fine-tuned (ours) & \textbf{5.5} & \textbf{420} & \textbf{4.1} & \textbf{288} & 7.3 & 598 & 5.0 & \textbf{354} & 40.5 & 208 & 12.4 & 266 \\
\midrule

non-pretrained
 & Baseline scratch
 & 2.3 & 837
 & \textbf{1.5} & \textbf{751}
 & \textbf{6.7} & \textbf{723}
 & 3.1 & \textbf{558}
 & \textbf{41.0} & \textbf{201}
 & 11.5 & 274 \\

 & CloudCLIP scratch (ours)
 & 2.5 & \textbf{829}
 & 1.1 & 1108
 & 5.3 & 860
 & \textbf{3.8} & 785
 & 36.7 & 271
 & \textbf{11.7} & \textbf{234} \\

 & TriCLIP (ours)
 & \textbf{3.7} & 878
 & 1.1 & 1150
 & 6.0 & 816
 & 3.4 & 854
 & 38.3 & 233
 & 11.1 & 300 \\

\bottomrule
\end{tabular}

\caption{City: held-out retrieval across patch configurations---R@1 (\%)
and median localisation error (m). Best result per column within each
group is shown in \textbf{bold}.}
\label{tab:sweep-city}
\end{table*}

\begin{table*}[!t]
\centering
\footnotesize
\setlength{\tabcolsep}{3pt}

\begin{tabular}{@{}llcccccccccccc@{}}
\toprule
 & Method
 & \multicolumn{2}{c}{p250/s250}
 & \multicolumn{2}{c}{p250/s125}
 & \multicolumn{2}{c}{p500/s500}
 & \multicolumn{2}{c}{p500/s250}
 & \multicolumn{2}{c}{p1000/s1000}
 & \multicolumn{2}{c}{p1000/s500} \\
\cmidrule(lr){3-4}
\cmidrule(lr){5-6}
\cmidrule(lr){7-8}
\cmidrule(lr){9-10}
\cmidrule(lr){11-12}
\cmidrule(lr){13-14}

 & & R@1 & geo
 & R@1 & geo
 & R@1 & geo
 & R@1 & geo
 & R@1 & geo
 & R@1 & geo \\
\midrule %
pretrained & Baseline finetuned & \textbf{13.6} & \textbf{1341} & \textbf{9.4} & \textbf{1360} & \textbf{28.4} & \textbf{723} & \textbf{16.2} & \textbf{1642} & \textbf{38.1} & \textbf{883} & \textbf{24.5} & \textbf{804} \\
 & Baseline frozen & 7.3 & 4833 & 4.6 & 5048 & 16.4 & 2512 & 7.3 & 4874 & 24.4 & 2446 & 14.3 & 2030 \\
 & CloudCLIP fine-tuned (ours) & 7.5 & 3579 & 3.3 & 5757 & 15.7 & 2838 & 7.7 & 3879 & 23.1 & 2487 & 13.5 & 2655 \\
\midrule

non-pretrained
 & Baseline scratch
 & \textbf{9.0} & \textbf{2699}
 & \textbf{5.6} & \textbf{5002}
 & \textbf{18.2} & \textbf{1546}
 & \textbf{9.0} & \textbf{3684}
 & \textbf{27.5} & \textbf{1727}
 & \textbf{16.2} & \textbf{1906} \\

 & CloudCLIP scratch (ours)
 & 6.3 & 6133
 & 2.6 & 8211
 & 12.4 & 3358
 & 6.7 & 6692
 & 21.2 & 3300
 & 10.8 & 3526 \\

 & TriCLIP (ours)
 & 6.1 & 6562
 & 3.9 & 6965
 & 12.3 & 4665
 & 7.4 & 6512
 & 23.0 & 2848
 & 12.0 & 3328 \\

\bottomrule
\end{tabular}

\caption{National: held-out retrieval across patch configurations---R@1 (\%)
and median localisation error (m). The best result per column within each
group is shown in \textbf{bold}.}
\label{tab:sweep-national}
\end{table*}

\begin{table*}[!t]
\centering
\footnotesize
\setlength{\tabcolsep}{3pt}

\begin{tabular}{@{}llcccccccccccc@{}}
\toprule
 & Method
 & \multicolumn{2}{c}{p50/s50}
 & \multicolumn{2}{c}{p50/s25}
 & \multicolumn{2}{c}{p100/s100}
 & \multicolumn{2}{c}{p100/s50}
 & \multicolumn{2}{c}{p250/s250}
 & \multicolumn{2}{c}{p250/s125} \\
\cmidrule(lr){3-4}
\cmidrule(lr){5-6}
\cmidrule(lr){7-8}
\cmidrule(lr){9-10}
\cmidrule(lr){11-12}
\cmidrule(lr){13-14}

 & & R@1 & geo
 & R@1 & geo
 & R@1 & geo
 & R@1 & geo
 & R@1 & geo
 & R@1 & geo \\

\midrule %
pretrained & Baseline finetuned & \textbf{8.0} & \textbf{600} & \textbf{0.9} & \textbf{582} & \textbf{14.3} & \textbf{489} & \textbf{4.0} & \textbf{436} & \textbf{24.0} & \textbf{414} & \textbf{12.9} & \textbf{432} \\
 & Baseline frozen & 5.4 & 857 & \textbf{0.9} & 961 & 11.2 & 600 & 2.7 & 690 & 17.5 & 656 & 9.8 & 447 \\
\midrule

non-pretrained
 & Baseline scratch
 & 2.2 & 1800
 & 0.0 & 1576
 & 7.2 & 1246
 & \textbf{2.7} & 1413
 & \textbf{22.6} & \textbf{655}
 & 7.6 & 843 \\

 & CloudCLIP scratch (ours)
 & \textbf{4.9} & \textbf{1070}
 & 0.0 & 1167
 & 6.3 & \textbf{879}
 & \textbf{2.7} & \textbf{960}
 & 18.9 & 722
 & 8.9 & 774 \\

 & TriCLIP (ours)
 & 3.1 & 1283
 & \textbf{0.9} & \textbf{1029}
 & \textbf{9.4} & 1070
 & \textbf{2.7} & 1013
 & 18.4 & 667
 & \textbf{9.4} & \textbf{630} \\

\bottomrule
\end{tabular}

\caption{City: Flickr zero-shot retrieval across patch configurations---R@1 (\%)
and median localisation error (m). The best result per column within each
group is shown in \textbf{bold}.}
\label{tab:flickr-city}
\end{table*}

\begin{table*}[!t]
\centering
\footnotesize
\setlength{\tabcolsep}{3pt}

\begin{tabular}{@{}llcccccccccccc@{}}
\toprule
 & Method
 & \multicolumn{2}{c}{p250/s250}
 & \multicolumn{2}{c}{p250/s125}
 & \multicolumn{2}{c}{p500/s500}
 & \multicolumn{2}{c}{p500/s250}
 & \multicolumn{2}{c}{p1000/s1000}
 & \multicolumn{2}{c}{p1000/s500} \\
\cmidrule(lr){3-4}
\cmidrule(lr){5-6}
\cmidrule(lr){7-8}
\cmidrule(lr){9-10}
\cmidrule(lr){11-12}
\cmidrule(lr){13-14}

 & & R@1 & geo
 & R@1 & geo
 & R@1 & geo
 & R@1 & geo
 & R@1 & geo
 & R@1 & geo \\
\midrule

pretrained
 & Baseline finetuned
 & \textbf{0.6} & 17770
 & \textbf{0.6} & \textbf{16621}
 & \textbf{4.7} & 17507
 & 0.3 & \textbf{17977}
 & \textbf{6.6} & 18650
 & 2.2 & 18563 \\

 & Baseline frozen
 & 0.3 & \textbf{16205}
 & 0.0 & 18318
 & 2.8 & \textbf{16829}
 & \textbf{0.9} & 18821
 & 3.4 & \textbf{18363}
 & \textbf{3.4} & \textbf{16609} \\

\midrule

non-pretrained
 & Baseline scratch
 & 0.3 & 18380
 & 0.3 & 17714
 & \textbf{4.4} & 17316
 & 0.6 & 18528
 & 1.3 & 20498
 & 0.9 & 17431 \\

 & CloudCLIP scratch (ours)
 & 0.0 & 17220
 & 0.3 & 16093
 & 3.8 & \textbf{15092}
 & \textbf{1.3} & \textbf{16097}
 & 0.9 & 17821
 & 1.9 & \textbf{13698} \\

 & TriCLIP (ours)
 & \textbf{0.9} & \textbf{15423}
 & \textbf{0.9} & \textbf{14906}
 & 2.8 & 16693
 & 0.6 & 16810
 & \textbf{6.9} & \textbf{16234}
 & \textbf{4.1} & 14469 \\

\bottomrule
\end{tabular}

\caption{National: Flickr zero-shot retrieval across patch configurations---R@1 (\%)
and median localisation error (m). The best result per column within each
group is shown in \textbf{bold}. 
}
\label{tab:flickr-national}
\end{table*}

\begin{table*}[t]
\centering
\small
\setlength{\tabcolsep}{4pt}
\begin{tabular}{llcccccccccccc}
\toprule
 & Method & \multicolumn{2}{c}{p250/s250} & \multicolumn{2}{c}{p250/s125} & \multicolumn{2}{c}{p500/s500} & \multicolumn{2}{c}{p500/s250} & \multicolumn{2}{c}{p1000/s1000} & \multicolumn{2}{c}{p1000/s500} \\
\cmidrule(lr){3-4}\cmidrule(lr){5-6}\cmidrule(lr){7-8}\cmidrule(lr){9-10}\cmidrule(lr){11-12}\cmidrule(lr){13-14}
 & & HO & FL & HO & FL & HO & FL & HO & FL & HO & FL & HO & FL \\
\midrule
pretrained & Baseline finetuned & \textbf{14.1} & 1.9 & \textbf{10.9} & \textbf{2.2} & \textbf{28.6} & \textbf{4.4} & \textbf{17.4} & 0.6 & \textbf{39.1} & 3.8 & \textbf{25.0} & 1.9 \\
 & Baseline frozen & 7.7 & \textbf{2.2} & 5.4 & 1.3 & 18.4 & 4.1 & 6.3 & \textbf{1.9} & 28.2 & \textbf{5.3} & 15.6 & \textbf{3.4} \\
\midrule
non-pretrained  & CloudCLIP scratch (ours) & 9.5 & 0.9 & 5.5 & 0.6 & 17.0 & 1.6 & 6.1 & \textbf{1.9} & 26.5 & 4.1 & 14.6 & 1.9 \\
\bottomrule
\end{tabular}
\caption{National (batch 32, 16\,384 points): R@1 (\%) on held-out Mapillary (HO) and zero-shot Flickr (FL) across patch configurations. The best result per column is shown in \textbf{bold}.}
\label{tab:sweep-national-batch3216384points}
\end{table*}

We evaluate all models on two query sets that probe complementary generalization regimes. 

\textbf{Held-out Mapillary (in-distribution).} Following the geographic split of
Section~\ref{sec:methodology}, we partition the training region (country or city) into
$250\,\text{m}\times250\,\text{m}$ cells and randomly hold out $5\%$ of them. Every
Mapillary image located in a held-out cell is removed from training and used for
validation. Holding out whole cells rather than individual images prevents an
evaluation query from being spatially adjacent to and thus trivially similar
to a training image, so the reported numbers reflect generalization to unseen
locations rather than memorization. Both training and query images come from
the same source (Mapillary), so this set measures in-distribution performance.

\textbf{Flickr (cross-domain, zero-shot).} We also collect $319$ geotagged
Flickr images taken in Luxembourg. Their locations are obtained directly from the GPS
metadata embedded in the uploaded image EXIF fields. They come from a different acquisition process than the Mapillary training images and are never seen during training, testing how well each model transfers to a new image distribution.

\textbf{Metrics.} For a query image we retrieve the nearest reference patch in the
shared embedding space and take its centre as the predicted location. We report
Recall@1 and the localization error, i.e.\ the distance between predicted and true location (median and mean, in metres).

Patch size controls the trade-off between gallery size, geometric context, and
localization precision. Larger patches contain more 3D structure and reduce the number of retrieval candidates, but their centres impose a coarser localization granularity. Smaller patches permit finer predictions, but provide less geometric context and create a larger, more ambiguous retrieval gallery. Recall@$K$ should therefore be read together with the metric error and the gallery size for each configuration, rather than compared across patch sizes in isolation.

\subsection{Training}\label{subsec:training}
All models use the losses and architectures of Section~\ref{sec:methodology}. We
compare six configurations, which can be divided into three pretrained methods and three from-scratch methods. We evaluate each method across the six patch configurations of the national
task (Table~\ref{tab:nationalpatches}) and the six of the city task
(Table~\ref{tab:Citypatches}). 

\subsubsection{Pretrained Methods}
\textbf{Baseline frozen DINOv3.} To isolate the effect of the reference
modality, we establish a conventional cross-view baseline that retrieves ground
images against satellite tiles with a shared DINOv3-base encoder. The first variant consists of one frozen encoder to which we append a small trainable MLP for each view. 

\textbf{Baseline trainable DINOv3.} Additionally, we run the same experiment on a similar setup, but with a fully trainable DINOv3-base encoders. We decrease the stepsize to $10^{-5}$ to ensure that we are only finetuning the model to the underlying task without losing the prior pretraining.

\textbf{CloudCLIP: fine-tuned Utonia PTv3.} Our presented CloudCLIP method with pretrained weights uses the standard architecture presented in Section \ref{sec:cloudclip}, where the PTv3 is initialized with the Utonia weights \cite{zhang2026utoniaencoderpointclouds}, a self-supervised encoder pretrained on 250,000 point clouds spanning remote sensing, outdoor LiDAR, indoor RGB-D scans and CAD objects. Its remote-sensing data makes it the closest available initialization for airborne patches, and it accepts inputs without colour or normals, which lets us zero-fill the missing normals. As for the trainable baseline, we fine-tune with a step size of $10^{-5}$. 

\subsubsection{From-Scratch Methods}

\textbf{ViT-s: from scratch.} For a comparable baseline, we trained a ViT-s from scratch on the same input images and replaced the LiDAR-scans by satellite images depicting the same region. The input image encoder is a frozen DINOV3-base similar to the experiments in the previous section. The ViT-s has a similar number of parameters than the small PTv3 described below. \\

\textbf{CloudCLIP: small PTv3 from scratch.} The point encoder is a PTv3 trained from
scratch on our data. In order to circumvent overfitting we reduce its channel widths and depth. The image branch is a frozen DINOv3-base with a trainable two-layer MLP head that preserves the $768$-dim embedding.\\

\textbf{TriCLIP.} TriCLIP uses the same small PTv3 as CloudCLIP that is being trained from scratch. Since we also have to align a satellite image and an input image tower, we append a fully trainable MLP for each. The image backbones (both DINOv3-base) are frozen during training.

\textbf{Optimization.} All models are trained with AdamW for 100 epochs at a batch size of 8 in mixed precision, using discriminative learning rates: randomly initialized components (the projection heads and the from-scratch point encoder) use $10^{-4}$, while pretrained backbones that are fine-tuned use $10^{-5}$, so that adapting to the task does not erase the pretrained representation. We use a weight decay of $0.05$, a linear warmup over the first 10 epochs followed by a cosine decay, and gradient clipping at a global norm of $1.0$. The InfoNCE temperature is $\tau = 0.07$, and the TriCLIP objective weights the satellite term with $\lambda = 1$. We validate every 5 epochs and report the epoch with the highest held-out Recall@1. All configurations shown in Tables \ref{tab:sweep-city}-\ref{tab:flickr-national} are run with a single seed on a single NVIDIA V100 (16\,GB). The baselines in Table \ref{tab:sweep-national-batch3216384points} ran on an identical GPU, however we had to run the CloudCLIP scratch experiments with 16,384 points using an H100 (80\,GB) GPU.

\textbf{Inputs and projection heads.} Images are resized to $224 \times 224$, the native resolution of the DINOv3 encoder, and normalized with ImageNet statistics. Each reference point cloud is represented by $N = 8192$ points, and every point is a six-dimensional vector of position and colour, with the 16-bit LAS colour channels rescaled to $[0,1]$. Clouds are centred on their centroid and scaled to the unit sphere, and PTv3 serializes them on a voxel grid of size $0.02$. The Utonia checkpoint expects nine input channels (position, colour and surface normals); we provide position and colour and zero-fill the three normal channels, which our patches do not carry. The shared embedding dimension is $d = 768$, inherited from the width of DINOv3-base. Each frozen tower is followed by a two-layer MLP head (Linear--GELU--Linear, $768 \to 768$); where a backbone is fine-tuned the corresponding head reduces to an identity projection, and the from-scratch ViT-s satellite tower uses a single linear layer ($384 \to 768$) to reach the shared dimension.

\paragraph{Results.}
 We report the held-out retrieval error in Tables~\ref{tab:sweep-city} and~\ref{tab:sweep-national} and the zero-shot Flickr transfer in Tables~\ref{tab:flickr-city} and~\ref{tab:flickr-national}, with each configuration trained once. Three observations stand out. First, the reference modality matters most at fine granularity: at $50$\,m patches CloudCLIP improves R@1 over the fine-tuned satellite baseline ($5.5\%$ vs.\ $3.7\%$ aligned, $4.1\%$ vs.\ $2.2\%$ overlapping) and reduces the median error by roughly two thirds ($420$\,m vs.\ $1191$\,m). Second, this advantage inverts with patch size: at $250$\,m and at every national configuration the satellite baseline leads, consistent with large tiles whose horizontal extent dominates the vertical structure encoded by the point cloud. Notably, the error advantage persists even where R@1 does not. At $p{=}100$\,m, $h{=}50$\,m CloudCLIP trails by $0.6$ points of R@1 yet localizes to $354$\,m against $880$\,m, which indicates that its failures remain geometrically local. Third, the coarse-scale deficit narrows with a larger point budget and batch size: Table \ref{tab:sweep-national-batch3216384points} raises the sample to $16\,384$ points and the batch size to $32$, which improves CloudCLIP from $6.3\%$ to $9.5\%$ R@1 at 250 m (s250) and from $21.2\%$ to $26.5\%$ at $1000$\,m, overtaking the frozen pretrained baseline at 250 m. Even though most configurations improve with the larger point budget, p500/s250 does not, and since point budget and batch size change together, their effects cannot be fully separated. TriCLIP behaves differently in and out of distribution: it is on par with CloudCLIP scratch on held-out Mapillary, but outperforms it on zero-shot Flickr retrieval in 4 of 6 country configurations, most clearly at 1000 m ($0.9\%$ to $6.9\%$ R@1), where it matches the fully fine-tuned satellite baseline (6.6\%). At city scale the effect is mixed (Table \ref{tab:flickr-city}). This suggests the satellite branch mainly regularizes against appearance shift at coarse granularity.

\paragraph{Limitations.} (i) Each configuration is trained with a single seed, so differences of about one R@1 point should not be over-interpreted. (ii) Point colours stem from satellite imagery and are not ablated, so the share of the fine-scale gain due to geometry alone remains open. (iii) All experiments use one country and one LiDAR survey. Therefore, the trained models are tied to Luxembourg’s terrain, vegetation and architecture, and transfer to other regions or acquisitions (e.g. the 2019 survey) is untested. As several countries, e.g. the Netherlands and Switzerland, publish open nationwide airborne LiDAR and our construction code is public, the benchmark can be extended directly.

\section{Conclusion}
In this work, we introduced CloudCLIP and its tri-modal extension TriCLIP, two contrastive methods that use LiDAR point clouds for image geo-localization. CloudCLIP retrieves against a gallery of point clouds instead of satellite tiles, and TriCLIP uses the point cloud as a shared anchor to jointly align ground-level and satellite imagery. We also constructed a nationwide multimodal benchmark spanning Luxembourg($\approx 2,600 \text{km}^2$), enabling evaluation across city and country scales, multiple patch sizes, and in-domain and cross-domain query sets.

Our experiments show that point-cloud retrieval is competitive with a strong satellite baseline at fine (city) scale, improving R@1 by $1.8$ points at $50$\,m patches and reducing the median localization error by $65\%$, but that it degrades at coarse scale, where the horizontal extent of a tile dominates the point cloud's vertical structure. Two results suggest this is not a ceiling of the modality: the error advantage survives at operating points where R@1 does not, and doubling the point budget and increasing batch size narrows the gap to the fine-tuned baseline at 250 m patches. Since the two galleries are strongest at different scales, a natural next step is a hierarchical system in which satellite retrieval selects candidate regions and point-cloud retrieval refines the location within them. We further find that the satellite branch of TriCLIP contributes little in-distribution but markedly improves zero-shot transfer to an unseen image source, indicating that a geometric anchor shared between views is most valuable precisely where appearance statistics change.
\section{Acknowledgements}
This research was funded, in whole or in part, by the Government of the Grand-Duchy of Luxembourg under the Cyber Research Hub framework. The experiments presented in this paper were carried out using the HPC facilities of the University of Luxembourg  {\small -- see \url{https://hpc.uni.lu}} ~\cite{VCPKVO_HPCCT22}. The views and conclusions expressed are those of the authors and do not necessarily represent the official position of the Government of the Grand-Duchy of Luxembourg.

\clearpage
{
    \small
    \bibliographystyle{ieeenat_fullname}
    \bibliography{main}
}

\end{document}